\documentclass[preprint,12pt]{elsarticle}

\usepackage[hidelinks]{hyperref}

\usepackage{amsmath,amssymb,amsfonts}
\usepackage{graphicx}
\usepackage{textcomp}
\usepackage{xcolor}
\usepackage[margin=1in]{geometry}
\usepackage{color, colortbl}

\definecolor{newcolor}{rgb}{.8,.349,.1}
\definecolor{Gray}{gray}{0.9}

\makeatletter
\def\ps@pprintTitle{%
  \let\@oddhead\@empty
  \let\@evenhead\@empty
  \def\@oddfoot{\reset@font\hfil\thepage\hfil}%
  \let\@evenfoot\@oddfoot}
\makeatother

\begin{document}

\begin{frontmatter}

\title{Compact Bilinear Pooling and Saliency-based Patch Selection for Blind Utility and Quality Assessment}

\author{Aladine Chetouani\corref{mycorrespondingauthor}}
\address{Laboratoire L2TI, University Sorbonne Paris Nord, France}

\cortext[mycorrespondingauthor]{Corresponding author}
\ead{aladine.chetouani@univ-paris13.fr}

\begin{abstract}
Many Image Quality Metrics (IQMs) have been proposed in the literature. These metrics are helpful especially for applications that focus on the perceived quality of the multimedia content. Utility (or usefulness) is another important concept that is linked more to the content of the image. Depending on the application, the utility or quality are privileged and thus both are relevant. In this paper, we propose a blind utility and quality estimator based on a saliency-based patch selection and the combination of features extracted from two Convolutional Neural Network (CNN) models. The former aims to focus on the regions that have more impact on our subjectivity, while the latter aims to extract relevant features for each task (i.e. quality and utility). Several pre-trained CNN models and pooling strategies were compared using the CU-Nantes dataset. To the best of our knowledge, this dataset is the only one available that gives subjective quality and utility scores for each image. Our method was compared to several state-of-the-art FR and NR quality and utility estimators. Experiment results show the efficiency of our approach.
\end{abstract}

\begin{keyword}
Image utility, Image quality, Convolutional Neural Network, Saliency-based Patch selection, Feature combination
\end{keyword}

\end{frontmatter}

\section{Introduction}
\label{sec:intro}

In recent decades, many Image Quality Metrics (IQMs) have been proposed in the literature \cite{Marius_Survey12}. These metrics are important indicators that focus especially on the perception of the observers in terms of quality. Utility is another concept that is linked more to the content of the image \cite{NICE}. It refers to the ability of an observer to extract information from the image. Depending on the application, the utility indicator is more important than that of quality, while in others, information on the quality of the image is privileged. For instance, the usefulness of the image is more important than the quality for video surveillance, while for TV transmission, the quality is favored. Hence, utility and quality are relevant concepts, which should be considered as indicators of image content. In \cite{RouseJOSA11}, the authors investigated the relationship between quality and utility. They concluded that there exists a nonlinear relationship between the two, and therefore accurate image quality estimators cannot accurately predict utility scores and vice versa. In other words, accurately predicting both scores simultaneously is a challenging problem.\\

Depending on the availability of the reference image, existing quality and utility estimators can be divided into three classes: Full Reference (FR) where the original image is expected to be available, Reduced Reference (RR) requiring only partial information from the reference image and, No Reference (NR), often referred to as blind, where only information from the distorted image is used.\\

A large number of blind quality estimators have been proposed in the literature. The first estimators developed were based on the use of handcrafted features \cite{BIQI, BLIINDS, DIVINE}. Recently, methods based on deep learning using Convolutional Neural Networks (CNNs) have been proposed with different approaches \cite{LeKang, Wu_CC17, Jia_Sal}.  Unlike quality estimators, only a few utility estimators have been proposed. Most of them employ handcrafted features (see Section \ref{sec:RelatedWorkUtility}). \\

In this study, we go further by developing a blind utility and quality estimator using the combination of deep learning-based features and a saliency-based patch selection. After decomposing the image into small patches, some of them are selected using a scanpath predictor that determines the relevant perceptual regions according to the saliency information. Two pre-trained CNN models (CNN1 and CNN2) are then used to extract specific features. The first model provides features related to quality, while the second model provides features related to utility. Compact Bilinear Pooling (CBP) method is applied to combine the two feature vectors \cite{CBP}. The resulting vector is finally fed to Fully Connected (FC) layers to predict the quality and utility scores of the image. Several models (AlexNet \cite{AlexNet}, VGG16, VGG19 \cite{VGG16} and ResNet \cite{ResNet}) and pooling strategies were employed to this end. Our method was evaluated on the CU-Nantes dataset which is, to the best of our knowledge, the only dataset available that gives subjective quality and utility scores \cite{RouseJOSA11}. We also compared the results to several state-of-the-art FR and NR quality and utility estimators. The results showed the effectiveness of our method with high correlations with the subjective scores. \\

Our previous studies addressed scanpath-based patch selection \cite{chetouani2020scanpath}, the combination of deep features \cite{chetouani2020mixing} and the joint prediction of quality and utility with a single CNN \cite{U_Q_ICIP19} separately. This paper brings them together.\\

In brief, the main contributions of this paper are:
\begin{itemize}
    \item A new deep-learning based scheme for simultaneously estimating the quality and utility of a given image is proposed. The framework exploits visual saliency information to focus on the most perceptual prominent regions of the image.

    \item Several pairs of CNN models and various pooling strategies are thoroughly analyzed for quality and utility prediction.

    \item A detailed analysis of the relationship between the extracted CNN quality and utility feature vectors as well as the similarity between the predicted scores and the subjective ones is presented.

    \item The proposed framework is compared to state-of-the-art quality and utility metrics.
\end{itemize}

The paper is organized as follows: Section \ref{sec:RelatedWork} reviews part of the current state-of-the-art on quality and utility assessments. Section \ref{sec:method} describes the proposed method. The experimental settings and the results obtained are presented and discussed in Section \ref{sec:exp}. Finally, Section \ref{sec:conclusion} gives conclusions.

\section{Related Work}
\label{sec:RelatedWork}

\subsection{Quality Assessment}
\label{sec:RelatedWorkQuality}

NR-IQMs predict image quality without information from the reference image. Two main approaches have been proposed in the literature: degradation-dependent and multi-degradation. Degradation-dependent metrics assume that the type of degradation contained in the image is known. The specificities of each type of degradation are thus used to estimate the quality. Among the existing metrics, some of them are dedicated to the blocking effect \cite{Nr_Blocking} (often based on boundary analysis), blur \cite{PCM09} (often based on edge analysis) and ringing effect \cite{NR_Ringing} (often based on NSS features). It should be noted that most of the existing measures are dedicated to the first two types of degradation and few of them are designed to estimate the quality of images with ringing effect. Moreover, these metrics can be used only for one type of degradation, which limits their use. To overcome this limitation, multi-degradation measures have been proposed. The latter estimate the quality of distorted images whatever the degradation type (blocking, blurring, ringing, noise, etc.). For this type of metrics, handcrafted-features are usually extracted and combined using machine learning. One of the first methods proposed consists of combining degradation-dependent metrics using an Artificial Neural Network (ANN) \cite {VPQM09}, while a Support Vector Machine (SVM) was used in \cite {BIQI}. Other interesting measures based on NSS features have been also proposed. For instance, NSS features were extracted to estimate the quality in the Wavelet \cite{DIVINE} domain as well as in the DCT \cite{BLIINDS} domain. \\

Recently, many studies have focused more on automatic learned features provided by CNN models \cite{NEURO_SHEN2021132,NEURO_GAO2017104}. In \cite{LeKang}, the authors developed a CNN model to estimate the quality of 2D images. The idea is quite simple and produced promising results. The image is first decomposed into RGB patches of size 32x32. After applying a local normalization, the patches are fed as inputs to the CNN model in order to predict the quality score of each patch. The overall quality score of the image is finally given by averaging the predicted patch scores. The authors extended the method by predicting simultaneously the quality and the degradation type \cite{Kang2}. Both previous methods consider the subjective quality score of the images, often called Mean Opinion Score (MOS), as the target. In other words, they assumed that the extracted patches have the same impact on the subjective judgment of observers. However, this assumption is not totally consistent with our Human Visual System (HVS) because observers are generally attracted by some regions. This issue is also discussed in \cite{KimMagazine}. Other interesting approaches have been proposed in the literature \cite{NEURO_DAI2018185,NEURO_JIANG202030,NEURO_LIANG202178}.\\

To reduce the impact of this assumption, methods incorporating additional steps have been proposed. In \cite{Prewitt}, a weight that is based on Prewitt filtering was calculated to predict the quality of the image. In \cite{Jia_Sal}, the authors used the saliency information to select the most perceptually relevant patches. After decomposing the image into RGB patches of size 32x32, the mean saliency of each patch is computed and only patches that have high mean saliency are fed to a CNN model to predict the quality. Saliency-based patch selection was also studied in \cite{chetouani2018saliency}, while \cite{chetouani2020scanpath} selects patches with a scanpath predictor. In \cite{chetouani2020mixing}, pairs of deep features are combined using different pooling strategies. In \cite{AbouelazizPR20}, a similar approach was proposed for 3D meshes. From 2D views of the saliency mesh, patches with high saliency value are selected and used as input to a CNN model. 2D views were also used with a CNN to predict the quality of 3D point clouds \cite{bourbia2023multiview}. In \cite{Bosse18}, the authors proposed an approach without reference by randomly selecting sub-regions. The quality of each sub-region is calculated and the overall quality score is given by a Support Vector Regressor.\\

More recent blind metrics go beyond these patch-based models. DB-CNN \cite{zhang2020dbcnn} pools the features of two CNNs bilinearly, one dedicated to synthetic distortions and the other to authentic distortions. This design is close to ours, but it predicts the quality only. Larger annotated datasets, such as KonIQ-10k \cite{hosu2020koniq} and PaQ-2-PiQ \cite{ying2020paq2piq}, made it possible to train deeper models on authentic distortions. Meta-learning \cite{zhu2020metaiqa} and a self-adaptive hyper network \cite{su2020hyperiqa} were also proposed. Transformers were then introduced to handle multi-scale representations \cite{ke2021musiq}, to capture non-local information \cite{golestaneh2022tres} and to apply attention across several dimensions \cite{yang2022maniqa}. TOPIQ \cite{chen2024topiq} uses semantic information to guide the network towards the important distorted regions. Unsupervised learning \cite{saha2023reiqa}, vision-language models \cite{wang2023clipiqa, zhang2023liqe} and large multi-modality models \cite{wu2024qalign} have also been explored. To the best of our knowledge, none of these methods predicts the utility.

\subsection{Utility Assessment}
\label{sec:RelatedWorkUtility}

As mentioned above, only a small number of utility estimators have been proposed in the literature. After studying the relationship between subjective utility and quality scores, a new estimator dedicated to utility prediction, called NICE (Natural Image Contour Evaluation) was proposed in \cite{NICE}. Starting from the observation that the utility of an image is linked to the ability of observers to recognize objects, NICE is based on the comparison of the contours of the reference image and its degraded version. After a wavelet decomposition of the reference image and its degraded version, the contours of each sub-image are identified from the gradient vectors derived from each wavelet sub-band. The overall utility score is finally given by comparing the contours identified on the reference image and its degraded version. In \cite{RouseJOSA11}, the authors performed a more in-depth analysis of the collected subjective quality and utility scores. They studied the relationship between utility scores and quality scores by analyzing their correlations for different levels of distortion (low, medium and high quality) and different contents. \\

In \cite{MS-DGU}, the authors proposed a utility metric called Multi-Scale Difference of Gaussian Utility (MS-DGU). The method is inspired by the well-known SIFT algorithm \cite{SIFT} and is based on the comparison to the number of extrema points of the reference image and its degraded version. The extrema points that represent the points with strong variations (i.e. the contours) are detected on several scales after a Difference of Gaussian (DoG) decomposition.\\

In \cite{ScottEI17}, the authors analyzed the interactions between the saliency and the utility by using three utility estimators (2 versions of NICE and MS-DGU), two quality estimators (SSIM \cite{SSIM} and VIF \cite{VIF}) and 14 saliency models. Each estimator was weighted by a saliency map following the procedure applied in \cite{ZhangTNNLS16}. The results showed that the performance of the utility estimators used was significantly improved by integrating saliency. \\

The role of structure and textural information in image utility and quality assessment tasks was recently studied in \cite{LingJPI18}. A new utility estimator called BF-M (Bilateral Filtering based Model) and based on the use of structure and texture characteristics was proposed. A bilateral filtering is first applied to extract structure and textural characteristics from the reference image and its distorted version. Dissimilarity scores are then computed between the structure and textural characteristics of the reference image and its degraded version through three estimators (NICE, HOW and LRI). The overall score is finally given by combining the dissimilarity scores. \\

In \cite{VGG_CNN}, the authors proposed the first utility estimator without reference using a modified version of the well-known VGG model \cite{VGG16}. Patches of size 32x32 are first randomly selected from the image. Each patch is then fed to the CNN model to predict its utility score. The overall utility score is finally given by averaging the predicted patch scores. In the same vein, a blind deep learning-based quality and utility estimator was proposed in \cite{U_Q_ICIP19}. A scanpath predictor is used to select a set of relevant patches \cite{LeMeurScan_15} that are then fed to a CNN model to predict both scores. \\

All the utility estimators described above were evaluated on the CU-Nantes dataset \cite{RouseJOSA11}. The latter provides utility and quality scores for a number of degraded images (for more details on the database, see section \ref{sec:dataset}). \\

More recently, utility was studied for machine perception, i.e. the usefulness of distorted images for computer vision tasks \cite{khan2022utility}, and large databases have been built for this purpose \cite{li2025mpd, wang2025miqa}. A utility-oriented database was also proposed for underwater images \cite{chen2022underwater}. \\

To summarize, existing utility estimators dedicated to human observers exploit either handcrafted features or a single CNN model. In this study, we go further by estimating simultaneously the quality and utility of an image without reference through the combination of deep learning-based features.\\

\section{Proposed Method}
\label{sec:method}

\begin{figure*}[htb!]
    \begin{center}
        \includegraphics[width=\textwidth]{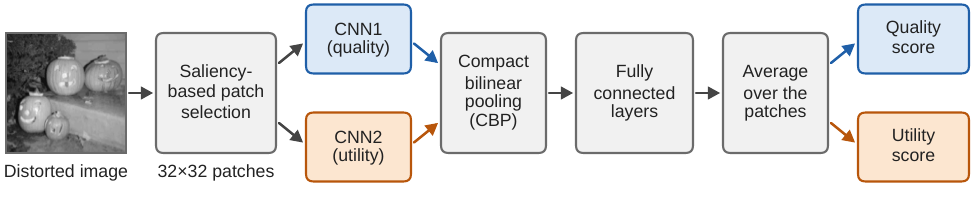}
\end{center}
\caption{Flowchart of the proposed method}
\label{fig-flowchart}
\end{figure*}

Fig. \ref{fig-flowchart} shows the general pipeline of the proposed method. From a given distorted image, a set of relevant patches are first extracted using a scanpath predictor. The selected patches are then used as inputs to 2 CNN models (CNN1 and CNN2), each dedicated to a given task (CNN1 for quality and CNN2 for utility). From the two models, two feature vectors are extracted and combined using CBP. The resulting vector is fed to FC layers to predict the quality and utility scores of each patch. The overall quality and utility scores are computed by averaging the predicted patch scores. Each of these steps is described in this section.

\subsection{Selection of relevant patches}
\label{sec:methodPatches}

\begin{figure}[h!]
    \begin{center}
        \includegraphics[width=\textwidth]{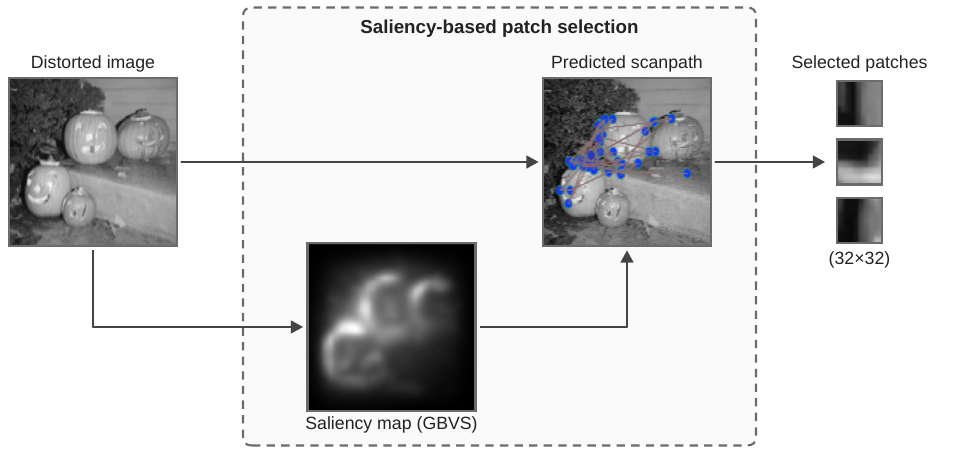}
    \end{center}
\caption{Patch selection based on saliency information.}
\label{PatchSelection}
\end{figure}

When observers analyze an image, they focus more on certain regions of the image. These regions, called salient regions, have specific characteristics (color, orientation, intensity, etc.) that attract our HVS and therefore have a significant impact on our subjective judgment. Previous work showed the benefit of integrating the saliency information on the image quality estimation process \cite{SalIQA_1, EUSIPCO18}. Here, we also exploited the saliency to assess the utility and the quality of an image. For that, a scanpath predictor that aims to mimic the behavior of the HVS when it faces an image was used \cite{LeMeurScan_15}. It detects where the observer looks within the scene by predicting fixation points of the scanpath and its saccades. The former correspond to the salient regions, while the latter give information about the position changes. Both are predicted according to the weights of the saliency map. Several models can be used to compute the saliency map \cite{MIT_SAL}. In this study, we opted for the Graph-Based Visual Saliency (GBVS) \cite{GBVS} model. Recent deep models such as SalyPath \cite{kerkouri2021salypath} could also be used. Saliency- and scanpath-based selections are compared in \cite{chetouani2023comparative}. Fig. \ref{PatchSelection} shows a scanpath of a given image predicted from the saliency map. The blue points are the predicted fixation points of the scanpath from which patches of size 32x32 were extracted and fed as input to the CNN models.\\

\subsection{CNN Models}
\label{sec:model}

For each patch selected, we extracted two feature vectors from two CNN models, labelled here CNN1 and CNN2, respectively. The first model (CNN1) is used to extract features related to the quality and the second (CNN2) extracts features related to the utility. To this end, different models and strategies can be applied. Some authors proposed their own models (from scratch) \cite{Jia_Sal}, while others used pre-trained models. As the number of images of the used dataset is quite limited, pre-trained models were used in this study. More precisely, we employed 4 pre-trained models, briefly described below: \\

\begin{itemize}
    \item \textbf{AlexNet:} In 2012, AlexNet was one of the first networks to point out the efficiency of CNN for classification tasks \cite{AlexNet}. Its architecture consists of 5 convolution layers and 3 fully-connected layers. The authors highlighted three main points: the popular activation function ReLU (Rectified Linear Unit), the dropout which consists in removing some connections between neurons of the fully connected layers to prevent over-fitting, and the overlap during the pooling step. \\

    \item \textbf{VGG:} Developed in 2014 by the Oxford Visual Geometry Group, VGG models use only 3x3 filters instead of the 11x11 and 5x5 filters employed in AlexNet's first two layers \cite{VGG16}. Several versions have been proposed with 11, 13, 16 and 19 layers. In this paper, \textbf{VGG16} and \textbf{VGG19} were employed.\\

    \item \textbf{ResNet:} The Residual Neural Network model was introduced in 2015 with the core idea that letting the stacked layers fit a residual mapping is easier than letting them directly fit the desired underlying mapping \cite{ResNet}. The authors introduce a so-called “identity shortcut connection” so that the output F(x) of each Conv-ReLU-Conv series is replaced by F(x)+x. Different versions were developed with 18, 34, 50 and 152 layers. The version we used in this paper is \textbf{ResNet50}. \\
\end{itemize}

\begin{figure}[h]
    \begin{center}
        \includegraphics[width=\textwidth]{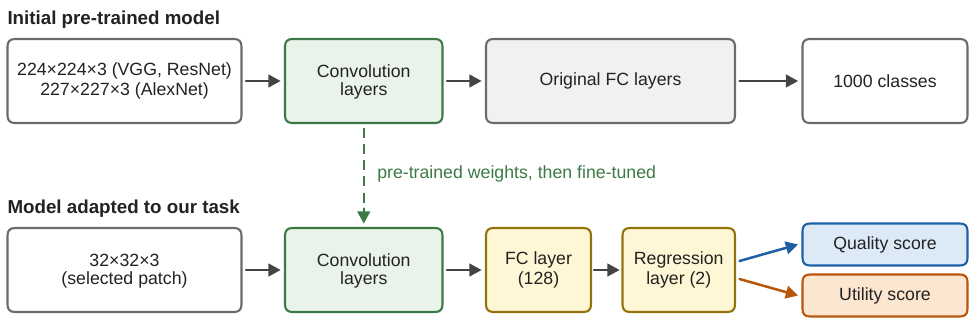}
    \end{center}
\caption{Pre-trained models adapted to our task.}
\label{ModifiedCNN}
\end{figure}

These models were modified and fine-tuned to adapt them to our task: we fixed their input sizes to 32x32 and we replaced their FC layers by one FC layer of size 128 and one regression layer of size 2. Fig. \ref{ModifiedCNN} summarizes the modifications applied.

\subsection{Compact Bi-linear Pooling}

The feature vectors thus extracted were combined to estimate quality and utility simultaneously. Different strategies have been proposed in the literature. Concatenation and element-wise multiplication/summation are among the most commonly used. The former allows an interaction between all features, while the latter (i.e. multiplication/summation) allow only an element-wise interaction. To benefit from the advantage of the two strategies (i.e. interaction between all features in a multiplicative way), Bi-linear Pooling (BP) was introduced in \cite{Lin2015}. It consists in applying the outer product between two vectors, resulting in a representation of high dimension. BP achieved state-of-the-art results with a significant increase in computational requirement. It was for instance applied to emotion recognition \cite{guetari2020emotion}.\\

\begin{figure}[h!]
    \begin{center}
        \includegraphics[width=\textwidth]{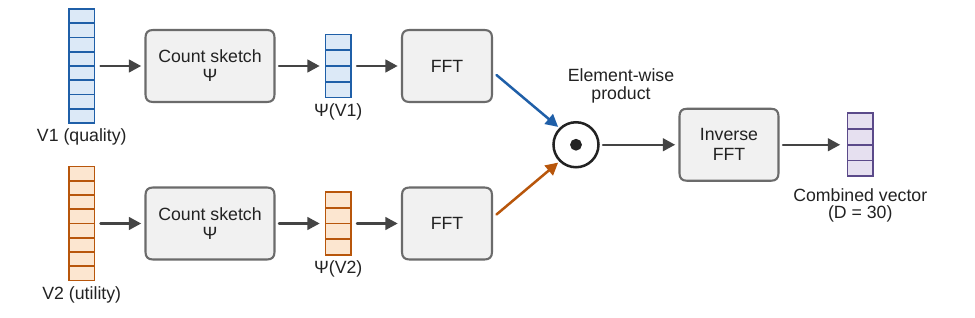}
    \end{center}
\caption{Compact Bilinear Pooling strategy.}
\label{fig-CBP}
\end{figure}

To reduce the high dimensional feature representation of BP while maintaining similar performance, CBP was proposed in \cite{CBP}. It was used to combine deep features for the classification of pottery sherds \cite{chetouani2020pottery}. As represented in Fig \ref{fig-CBP}, CBP consists in projecting the two vectors into a lower dimension $D$ before combining them. In \cite{PhamCountCketch}, the authors demonstrated that the Count Sketch (CS) projection $\Psi$ of the outer product of two vectors (V1 and V2) can be expressed as the convolution of the two features after CS projection: $ \Psi (V1 \circledast V2) = \Psi (V1) * \Psi (V2) $, where $ * $ is the convolution operator. This operation can be then converted into an element-wise product in the frequency domain: $ \Psi (V1 \circledast V2) = FFT ^ {- 1} (FFT (V1) \odot FFT (V2)) $. Because of its low dimensional feature representation and its capacity to maintain similar performance, CBP was retained and compared to the other pooling strategies. After several tests, the size of the projected feature vector (D) through the CS projection was set to 30.\\

To predict the quality and the utility scores, the resulting vector was then fed to 2 FC layers. The first FC layer is of size 128 and is followed by a (ReLU + dropout) layer. The last FC layer is composed of 2 regression layers to predict the quality and the utility of each patch. The scores thus achieved were averaged to obtain the quality and utility scores of the whole image.

\subsection{Dataset}
\label{sec:dataset}

\begin{figure}[h!]
    \begin{center}
        \includegraphics[width=1\textwidth]{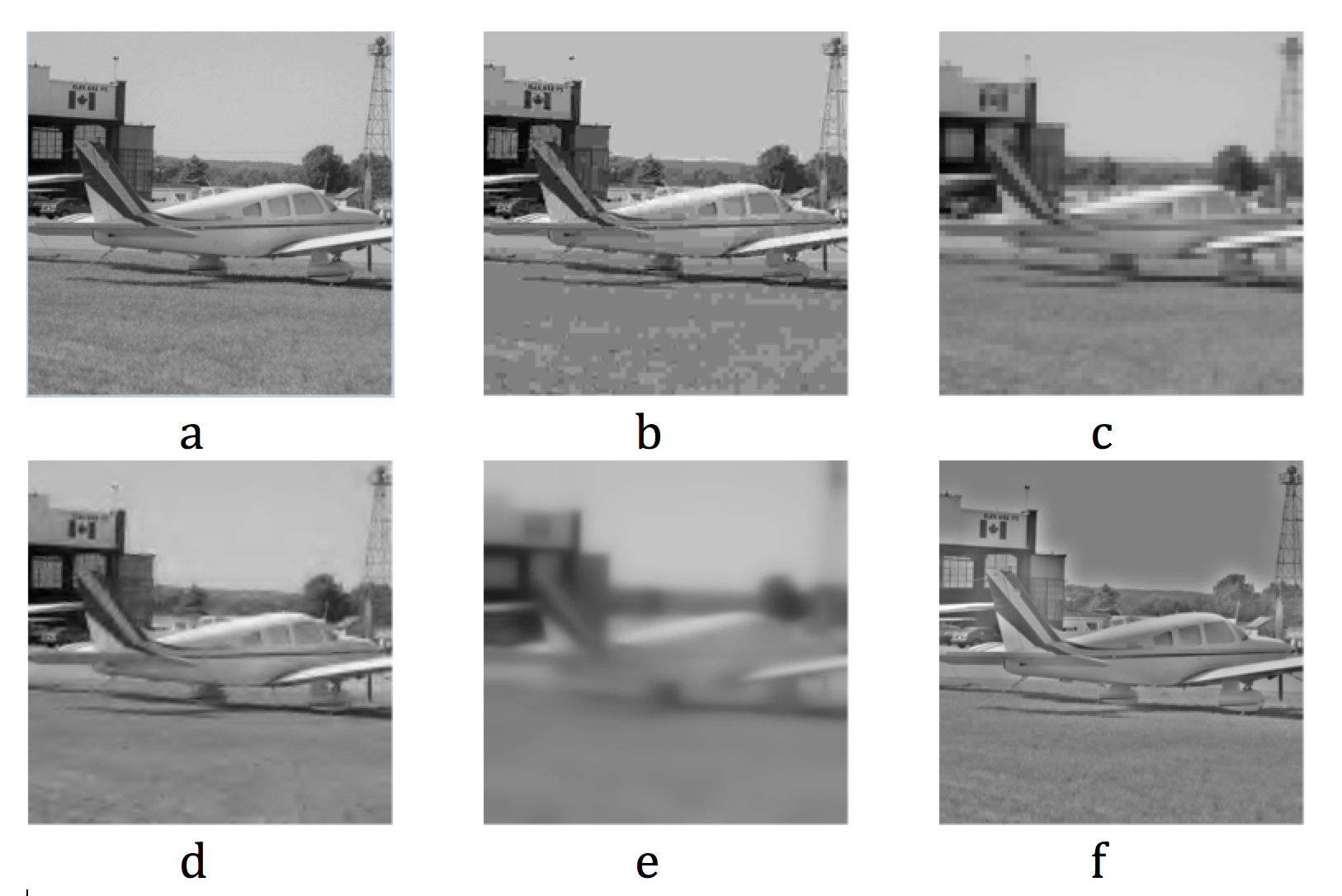}
    \end{center}
\caption{Dataset: a) pristine image and b-f) its degraded versions}
\label{fig-dataset}
\end{figure}

The CU-Nantes dataset was used to evaluate the efficiency of our method \cite{RouseJOSA11}. This dataset consists of 9 pristine images of size 512x512 from which 235 degraded images were derived by applying 5 different types of degradation: JPEG compression (JPEG), DC Blocking, JPEG2000+DCQ (JP2K), Texture Smoothing (TS) and Texture Smoothing + High pass Filtering (TS+HPF). For each of the 235 degraded images, subjective quality and utility scores were provided from 82 observers. Fig \ref{fig-dataset} shows a pristine image and its degraded versions. To the best of our knowledge, it is the only available dataset that provides both scores.\\

\section{Experimental results}
\label{sec:exp}

\subsection{Training protocol and evaluation criterion}
\label{sec:TrainingProtocol}

During the training step, the dataset was split into training-validation and test sets 9 times. At each time, we selected 8 pristine images and its degraded versions for the training-validation set. The rest (i.e. 1 pristine image and its degraded versions) were then used to test the model. Therefore, images used during the test step were thus completely different from those used during the training-validation set. \\

To train our models, the Stochastic Gradient Descent (SGD) was used as optimization function with a learning rate and a momentum set to 0.01 and 0.9, respectively. The batch size and the number of epochs were fixed to 16 and 100, respectively. Each pair of models was evaluated every 500 iterations using the validation set. After each epoch, patches of the training set were shuffled and the model was saved. The model that provided the best performance was finally kept.\\

To quantify our results, common criteria are used: Linear Pearson Correlation Coefficient (PCC) and Spearman Rank Correlation Coefficient (SROCC). Both are computed between the subjective scores and the predicted ones. The former evaluates the prediction accuracy, while the latter evaluates the monotonicity. We mapped the predicted scores to the subjective ones by applying a nonlinear logistic function, often used in this area \cite{VQEG} as follows:\\

\begin{equation}
Q = \beta_{1} (\frac{1}{2}-\frac{1}{1+e^{-\beta_{2}(Q_p-\beta_3)}}) + \beta_4*Q_p+\beta_5
\label{Logistic}
\end{equation}
where $Q_p$ and $Q$ are the predicted score and the mapped score, respectively.\\

It is worth noting that the correlations are computed after concatenating the predicted scores of the 9 test sets. \\

\subsection{Ablation study}
\label{sec:Ablation}

\subsubsection{Model comparison and impact of the number of fixation points}
\label{sec:ModelPatchImpact}

\begin{figure*}[h!]
    \begin{center}
        \includegraphics[width=1\textwidth]{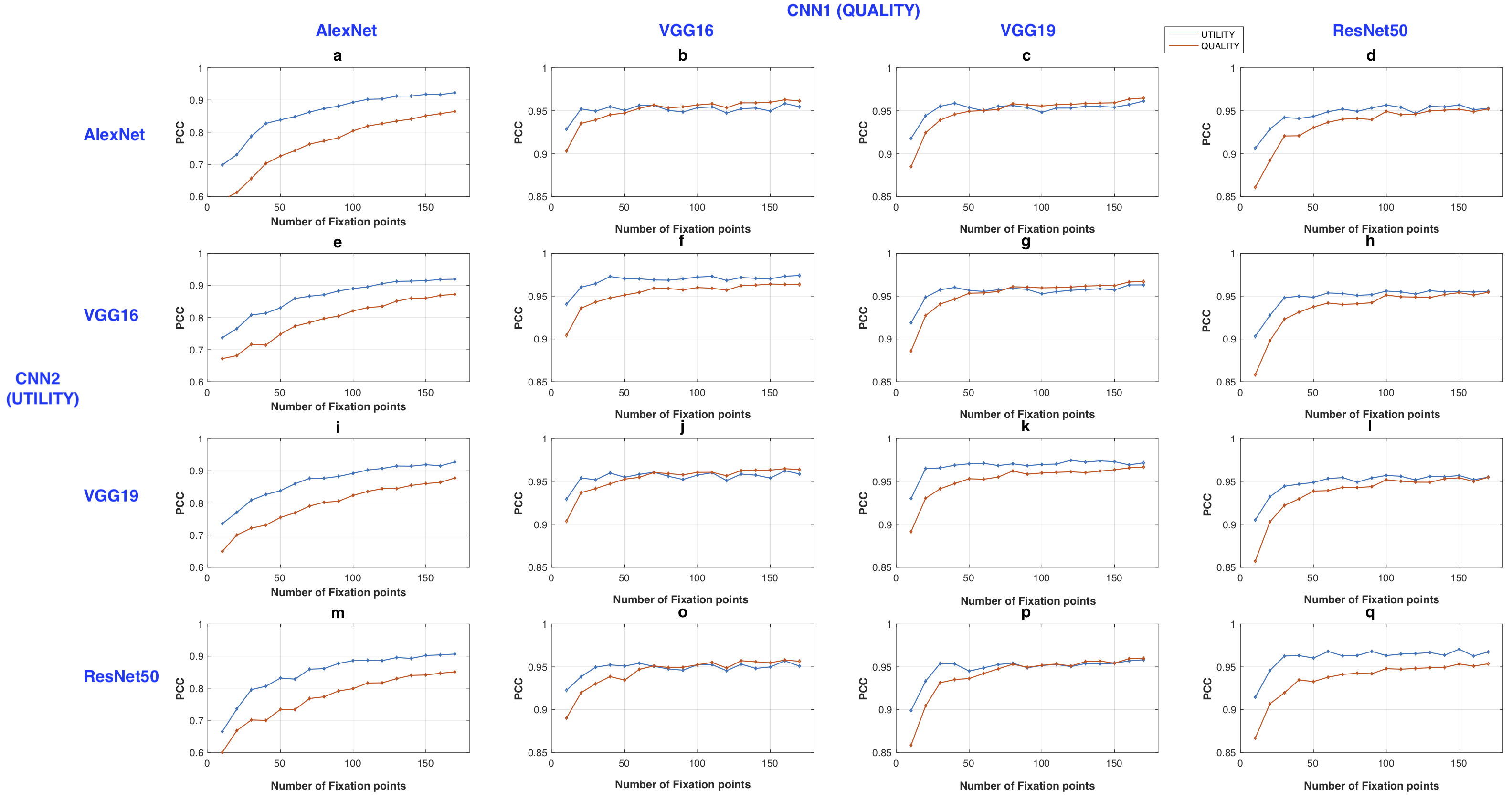}
    \end{center}
\caption{PCC obtained with each pair of models by varying its number of fixation points from 10 to 170. Blue and red curves represent respectively the PCC achieved for utility and quality predictions.}
\label{fig-ModelComb}
\end{figure*}

In order to select the best pair of CNN models, we first evaluated the performance of all possible CNN pairs (i.e. 16 possibilities) by varying, for each of them, the number of fixation points from 10 to 170. Fig. \ref{fig-ModelComb} shows the results obtained for both quality and utility estimation. A given pair of CNNs is represented by one of the CNN1 models (column) and one of the CNN2 models (row). For instance, the results of the pair VGG19-AlexNet are shown in Fig. \ref{fig-ModelComb}.c. Blue and red curves are the correlations achieved for the utility and the quality, respectively. \\

From these plots, several observations can be made:

\begin{itemize}
    \item As expected, performances increased with the number of fixation points, since the number of patches of the training set increased. \\

    \item For small numbers of fixation points, the prediction of utility was more accurate than that of quality. This difference decreased with the increase in the number of fixation points. \\

    \item For some pairs of CNNs, the quality prediction was more accurate than the utility one (for instance, Fig. \ref{fig-ModelComb}.b and \ref{fig-ModelComb}.c). \\

    \item As shown in Fig. \ref{fig-ModelComb}.a, \ref{fig-ModelComb}.e, \ref{fig-ModelComb}.i and \ref{fig-ModelComb}.m, poorer correlations were obtained only when AlexNet was used to extract quality features. \\

    \item Combinations that do not involve AlexNet (i.e. VGG16, VGG19 and ResNet50) had high correlations, even for small numbers of fixation points (see Fig. \ref{fig-ModelComb}.f-h, \ref{fig-ModelComb}.j-l and \ref{fig-ModelComb}.o-q). \\

    \item The best performance was reached by the pair VGG19-VGG19 for 120 fixation points (PCC=0.975 for utility and PCC=0.961 for quality) as shown in Fig. \ref{fig-ModelComb}.k. \\
\end{itemize}

To highlight the performance gain acquired by employing the saliency-based patch selection, the correlations with and without this step were also computed for different pairs of CNN models. Table \ref{ModelComp} presents the results achieved for different combinations where the best results are highlighted in bold. As can be seen, the proposed saliency-based patch selection improved the performance for both quality and utility predictions, except for the combination AlexNet-AlexNet. For the latter, the quality prediction decreased (PCC from 0.849 to 0.810), while a clear increase was noted for utility. The highest performance gain was given by the combination ResNet50-ResNet50 (PCC from 0.910 to 0.948 for quality and from 0.854 to 0.965 for utility), while VGG19-VGG19 achieved the best overall performance.\\

\begin{table*}[h!]
\caption{\label{ModelComp}Performance comparison with and without the saliency-based patch selection. The number of fixation points was fixed to 120. The best results are represented in bold.}
\centering
\resizebox{\textwidth}{!}{%
\begin{tabular}{|l|c|c|c|c|c|c|c|c|}
\hline
\hline
  & \multicolumn{4}{c|}{\textbf{With saliency selection}} & \multicolumn{4}{c|}{\textbf{Without saliency selection}}  \\
\cline{2-9} \textbf{Model} & \multicolumn{2}{c|}{\textbf{Quality}} & \multicolumn{2}{c|}{\textbf{Utility}}  & \multicolumn{2}{c|}{\textbf{Quality}} & \multicolumn{2}{c|}{\textbf{Utility}}  \\
\cline{2-9}& \textbf{PCC} & \textbf{SROCC} & \textbf{PCC} & \textbf{SROCC} & \textbf{PCC} & \textbf{SROCC} & \textbf{PCC} & \textbf{SROCC}  \\ \hline
\textbf{AlexNet-AlexNet} &  0.810&   0.821	    &    0.902  & 0.908	&   0.849	    &   0.856	  &    0.802  & 0.80 \\ \hline
\textbf{VGG16-VGG16}	&   0.958	&   0.962 &   0.967  & 0.965 &   0.939	&   0.938	    &   0.923  & 0.930 \\ \hline
\textbf{VGG19-VGG19}	&  \textbf{0.961}	&  \textbf{0.964}	    &  \textbf{0.975}  & \textbf{0.973} &   \textbf{0.941}	&   \textbf{0.941}	    &   \textbf{0.930}  & \textbf{0.932} \\ \hline
\textbf{ResNet50-ResNet50}	&  0.948	&  0.951	    &  0.965  & 0.963 &    0.910	&   0.912	    &   0.854  & 0.859  \\ \hline
\hline
\end{tabular}}

\end{table*}

We also calculated the correlations for each distortion of the dataset. Table \ref{DegComparison} shows the correlations obtained. As can be seen, our method accurately predicted the utility and quality for the four degradation types considered. Utility was always better predicted than quality, except for JP2K where quality achieved slightly better correlations. The best quality and utility predictions were reached for JP2K and TS, respectively. \\

\begin{table}[h!]
\caption{\label{DegComparison}PCC and SROCC obtained for each degradation type of the CU-Nantes dataset using VGG19-VGG19 as feature extractors and 120 fixation points.}
\centering
\begin{tabular}{|l|c|c|c|c|}
\hline
\hline
\textbf{Degradation type} & \multicolumn{2}{c|}{\textbf{Utility}} & \multicolumn{2}{c|}{\textbf{Quality}}   \\
\cline{2-5}& \textbf{PCC} & \textbf{SROCC} & \textbf{PCC} & \textbf{SROCC} \\ \hline
\textbf{JPEG}	&  0.972  	& 0.968   & 0.966   &   0.958\\ \hline
\textbf{JP2K}	&  0.974  	& 0.968   & 0.978   &   0.972\\ \hline
\textbf{TS}	    &  0.981  	& 0.968   & 0.977   &   0.957\\ \hline
\textbf{TS+HPF}	&  0.961  	& 0.962   & 0.942   &   0.950\\ \hline

\hline
\end{tabular}
\end{table}

\subsubsection{Pooling comparison}
\label{sec:Pooling}

To show the relevance of using CBP as pooling strategy, the results obtained were compared to some common pooling strategies: \\

\begin{itemize}

    \item \textbf{Concatenation (Concat):} It consists in concatenating two vectors, resulting in a vector of size equal to the length of the two vectors. It allows all features to interact.\\

    \item \textbf{Element-Wise:} It consists in applying an operation element by element between two vectors (sum, product, average, etc.), allowing an element-wise interaction. Element-Wise Product (EWP) and Element-Wise Sum (EWS) are the most widely employed. Both were considered here as well as their concatenation (Concat (EWP, EWS)).\\

    \item \textbf{Convolution (Conv):} It consists in calculating the convolution between two vectors. It creates a linear projection of the features and is often used to reduce the data size.\\

    \item \textbf{Bilinear Pooling (BP) \cite{Lin2015}:} It consists in applying the outer product between two vectors, producing a high dimensional feature representation. However, unlike the previous pooling strategies, it allows a multiplicative interaction between all features. \\

\end{itemize}

Table \ref{CombStrategy} shows the correlations obtained for each pooling strategy as well as their number of learnable parameters required. The latter was computed as follows: $S*128*2$ where $S$ is the size of the vector, 128 is the number of neurons of the first FC layer and 2 is the number of outputs. As can be seen, close performances were achieved for all pooling strategies. The differences were mainly on the number of learnable parameters. CBP provided a more compact representation with only 7680 learnable parameters, which was about 88\% and 77\% less than Concat (65536) and EWP or EWS (32768), respectively. \\

\begin{table*}[h]

\caption{\label{CombStrategy} Pooling strategy comparison with CNN1=VGG19 and CNN2=VGG19. The number of fixation points was fixed to 120.}
\centering
\resizebox{\textwidth}{!}{%
\begin{tabular}{|l|c|c|c|c|c|}
\hline
\hline
\textbf{Pooling strategy} & \multicolumn{2}{c|}{\textbf{Quality}} & \multicolumn{2}{c|}{\textbf{Utility}}  & \textbf{Number of parameters} \\
\cline{2-5}& \textbf{PCC} & \textbf{SROCC} & \textbf{PCC} & \textbf{SROCC} & \textbf{[Vector size*FC size* Output size]}\\ \hline
\textbf{Concat  }	&   0.961	    &   0.964	    &    0.974  & 0.973	& 65536 [(128+128)*128*2]\\ \hline
\textbf{EWP}	&   0.960	&   0.963	    &   0.973  & 0.972 	& 32768 [128*128*2]\\ \hline
\textbf{EWS}	&   0.960	&   0.964	    &   0.974  & 0.972 & 32768 [128*128*2]\\ \hline
\textbf{Concat(EWP,EWS)}	&   0.961	    &   0.964	     &   0.974  & 0.973  &  65536 [(128+128)*128*2]\\ \hline
\textbf{Conv}	&    0.960	    &   0.964  & 0.974 & 0.973 & 32768 [128*128*2]\\ \hline
\textbf{Bilinear Pooling}	&  0.961	&   0.964	    &   0.974  & 0.972 & 4194304 [(128*128)*128*2]\\ \hline
\textbf{CBP}	& 0.961	& 0.964 & 0.975  & 0.973 & \textbf{7680 [30*128*2]}\\ \hline
\hline
\end{tabular}}

\end{table*}

\begin{figure*}
    \begin{center}
        \includegraphics[width=1\textwidth]{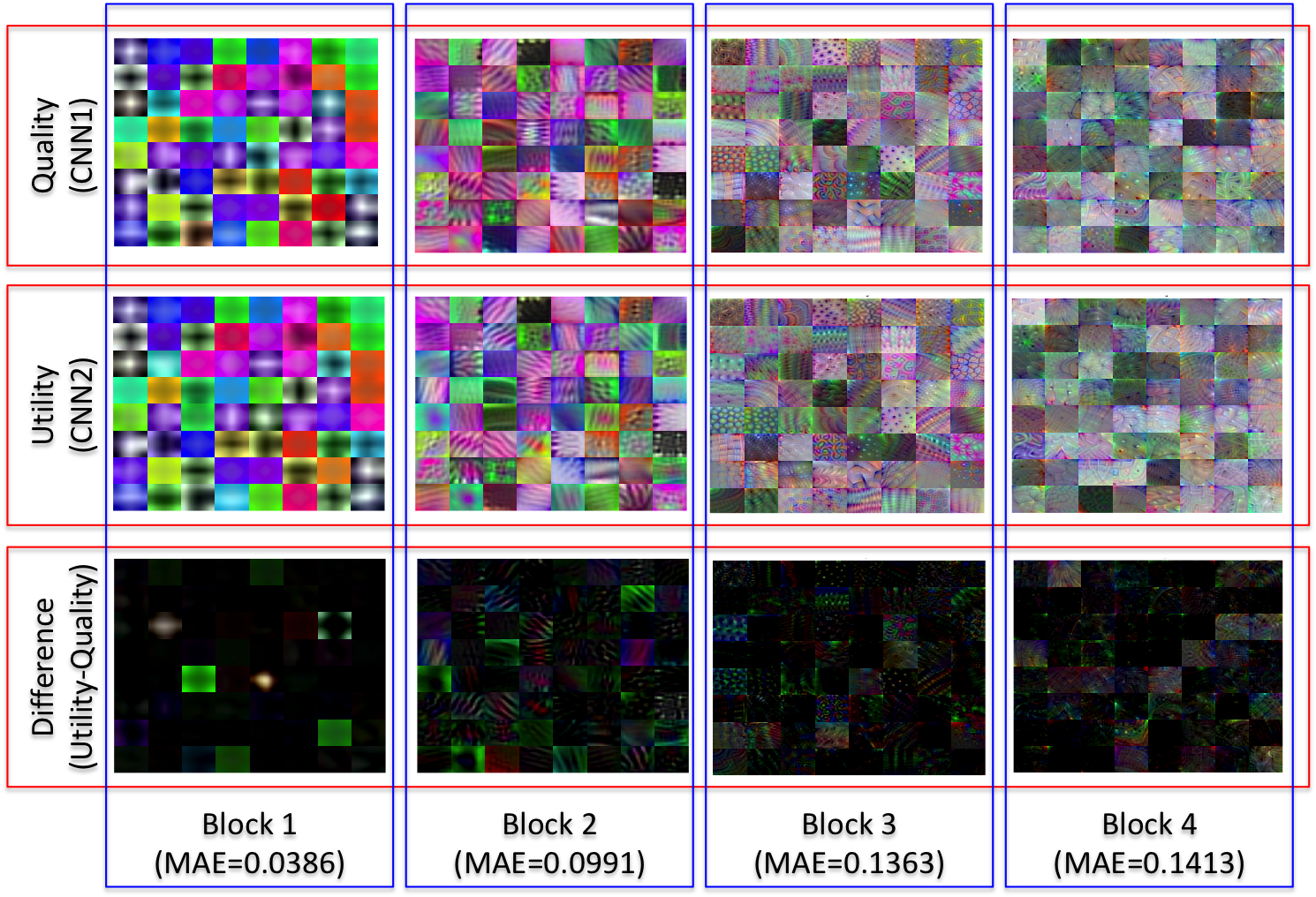}
\caption{Filters of the models CNN1 and CNN2 employed as quality and utility extractors, respectively. The first and second rows are filters of CNN1 and CNN2 respectively, while the third row shows the difference between the two in terms of Mean Absolute Error (MAE). The four columns represent the first four blocks of the models, where each block consists of a succession of convolutional layers followed by one Max Pooling layer.}
\label{fig-LearnedFilters}
\end{center}
\end{figure*}

Based on the results obtained, the following configuration was retained:\\

\begin{itemize}
    \item \textbf{Models employed:} CNN1=VGG19 and CNN2=VGG19
    \item \textbf{Number of fixation points:} 120
    \item \textbf{Dimension after projection:} 30
    \item \textbf{Pooling strategy:} CBP\\
\end{itemize}

In other words, the quality and utility scores of a given image are computed by extracting 120 feature vectors (i.e. number of extracted patches) from 2 different VGG19 models and combining them using CBP with D=30.

\subsection{Quality vs. Utility}

In this section, we study the relationship between features extracted as well as the predicted and subjective scores. For that, the filters of each model (i.e. CNN1 and CNN2) were first compared and the distribution of the subjective and predicted scores was then analyzed.\\

\subsubsection{Quality features vs. Utility features}
\label{sec:FeaturesAnalysis}

In Fig. \ref{fig-LearnedFilters}, we show a sample of 64 filters of different layers of the two models, CNN1 and CNN2, used as quality and utility feature extractors, respectively. The first and second rows show the filters of CNN1 and CNN2 respectively, while the third row shows the difference between the two in terms of Mean Absolute Error (MAE). The four columns represent the first four blocks of the models, where each block consists of a succession of convolutional layers followed by one Max Pooling layer (i.e. one of the specificities of VGG-based models). These blocks are labelled here Block 1 - Block 4.\\

\begin{figure}[ht!]
    \begin{center}
        \includegraphics[width=0.8\textwidth]{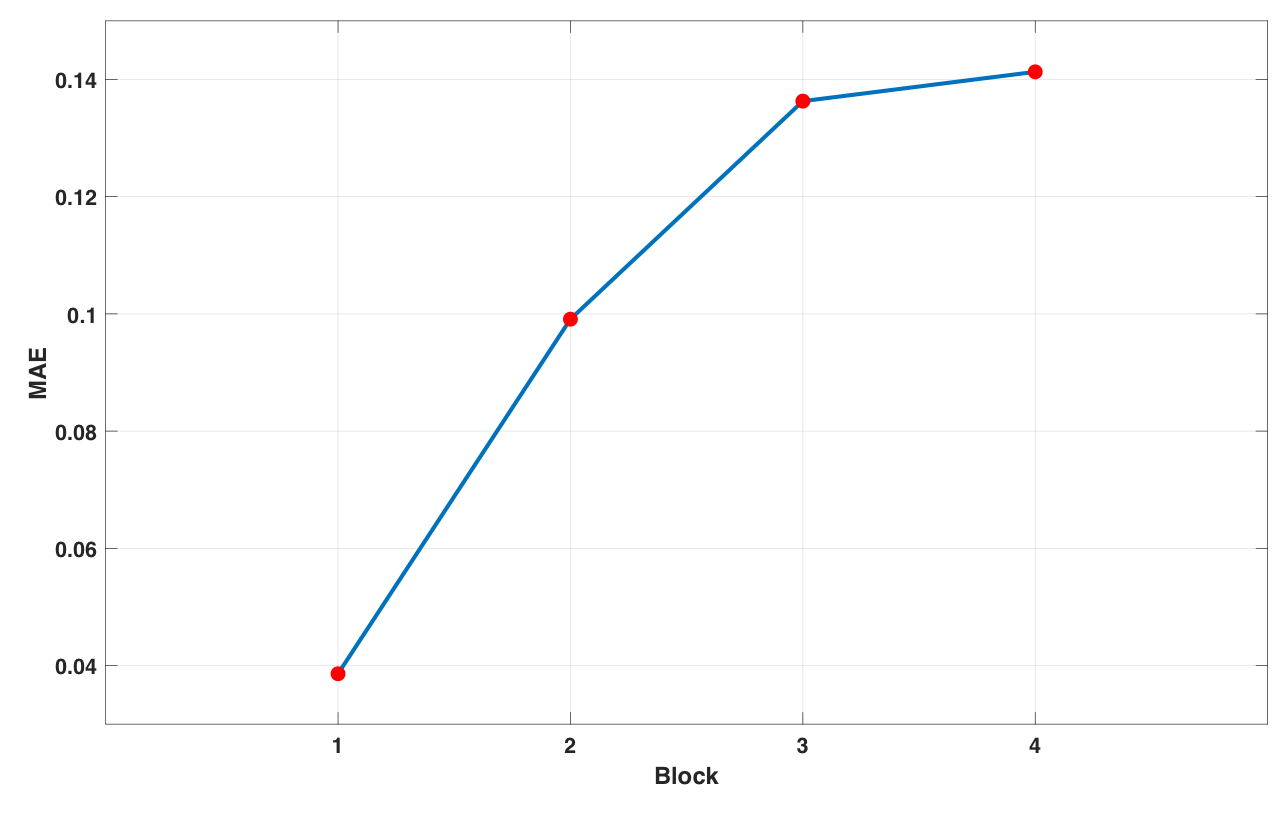}
    \end{center}
\caption{Mean Absolute Error across the blocks.}
\label{fig-MAE_Block}
\end{figure}

As can be seen, the filters of Block 1 of the two models mainly extracted edges from different angles and were similar, with only a few localized differences as proved by the low MAE (MAE=0.0386) obtained. The filters of Block 2 of the two models extracted more complex features with more sophisticated filters. The differences between the filters were more noticeable but remain similar (MAE=0.0991). The filters of Blocks 3 and 4 were less interpretable but it seems that they provided features dedicated to their task with intrinsic structures and more detailed filters. The differences between the filters of the two models were thus much more pronounced with some similar filters (MAE=0.1363 for the Block 3 and MAE=0.1413 for the Block 4). Fig. \ref{fig-MAE_Block} shows the evolution of the MAE across the blocks. As can be seen, the curve started from a very low value and increased quickly until stabilizing after Block 2. \\

Therefore, the two models provided similar features on the first layers, while deeper layers gave more specific features adapted to their context (i.e. quality or utility). It means that the relationship stated in \cite{RouseJOSA11} was well integrated in the two CNN models.\\

\subsubsection{Predicted scores vs. Subjective scores}
\label{sec:DistAnalysis}

\begin{figure}[h!]
    \begin{center}
        \includegraphics[width=0.9\textwidth]{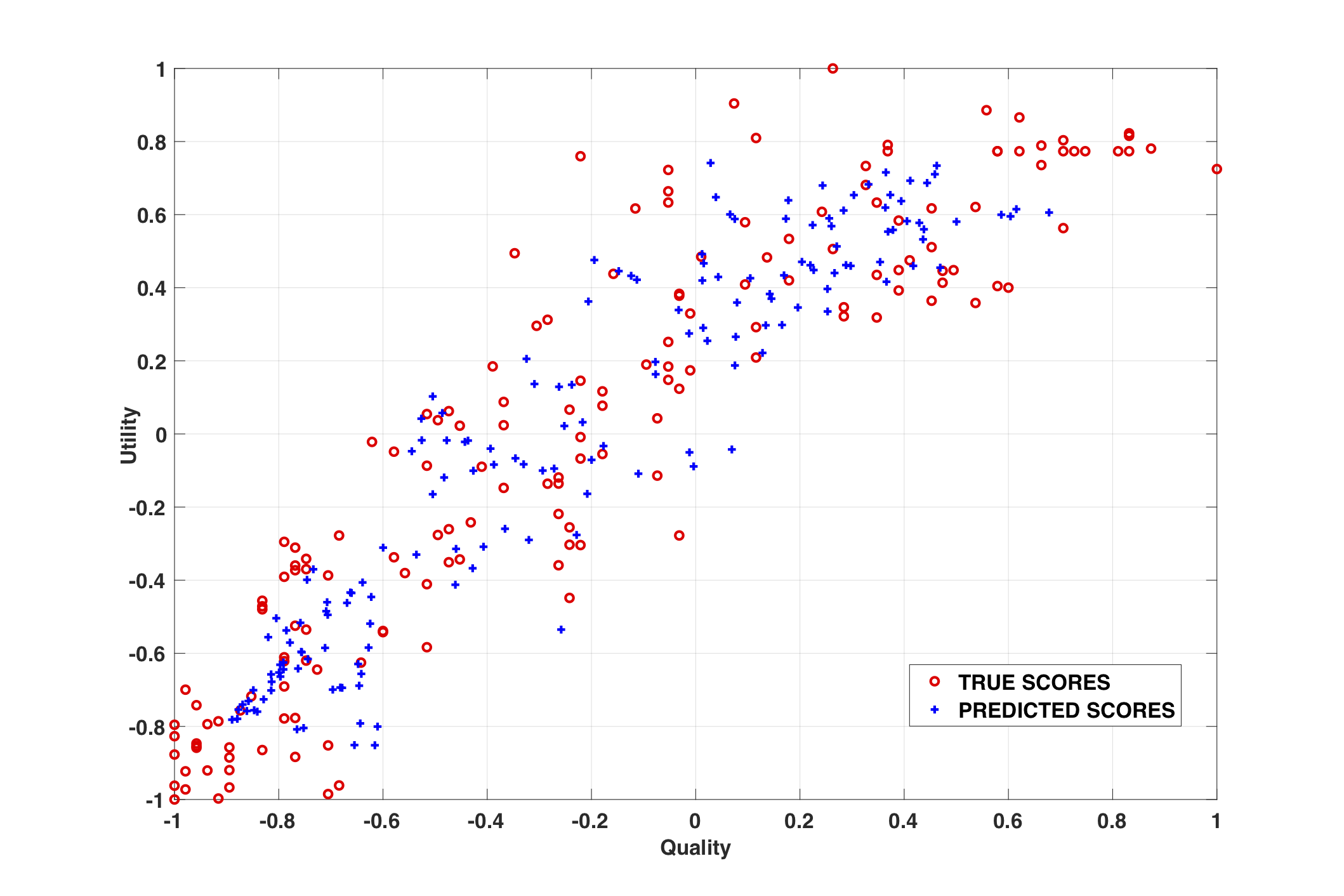}
    \end{center}
\caption{Quality vs. utility of the predicted scores and the subjective ones. Red and blue points represent the subjective and the predicted scores, respectively.}
\label{fig-QualityVsUtility}
\end{figure}

Here, we studied the similarity between the predicted quality and utility scores by analyzing their relationships as well as their distributions. Fig. \ref{fig-QualityVsUtility} shows the quality versus the utility of the predicted and the subjective scores. Red and blue points represent the subjective and predicted scores, respectively. As can be seen, the subjective and the predicted scores follow the same trend with similar distributions. However, the predicted scores are less dispersed which implies no perfect correlations between both. \\

\begin{figure}[h!]
    \begin{center}
        \includegraphics[width=0.9\textwidth]{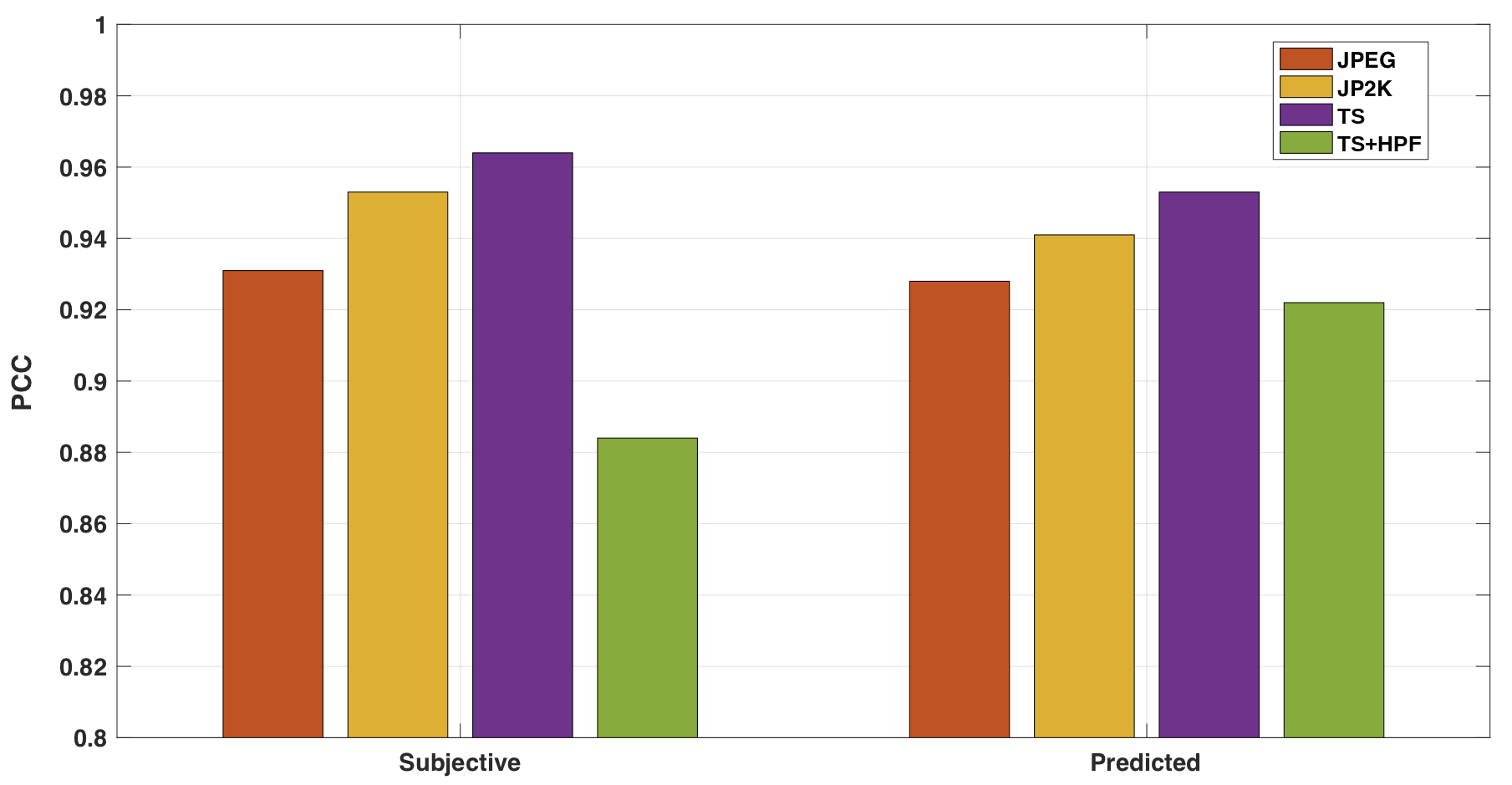}
    \end{center}
\caption{Correlations computed between the subjective quality and utility scores as well as those computed between the predicted quality and utility scores for each degradation type.}
\label{fig-Deg_GroundPredictedPlot}
\end{figure}

We also compared the relationship between the subjective quality and utility scores as well as the relationship between those predicted by computing the correlation between the two scores for each distortion. It is worth noting that the correlation was already used to analyze the relationship between the quality and utility scores using only the subjective scores \cite{RouseJOSA11}. In this study, the correlation was adopted rather for comparing the similarity between the subjective and the predicted scores. Fig. \ref{fig-Deg_GroundPredictedPlot} shows the correlations obtained for each degradation type. As can be seen, both correlation distributions had the same shape with lower correlations achieved by our method, except for TS+HPF. This means that the relationship between the quality and the utility scores provided by our method was lower than  the relationship between the subjective ones. The highest and the lowest correlations were obtained for TS and TS+HPF, respectively. \\

\begin{figure}[h!]
    \begin{center}
        \includegraphics[width=0.9\textwidth]{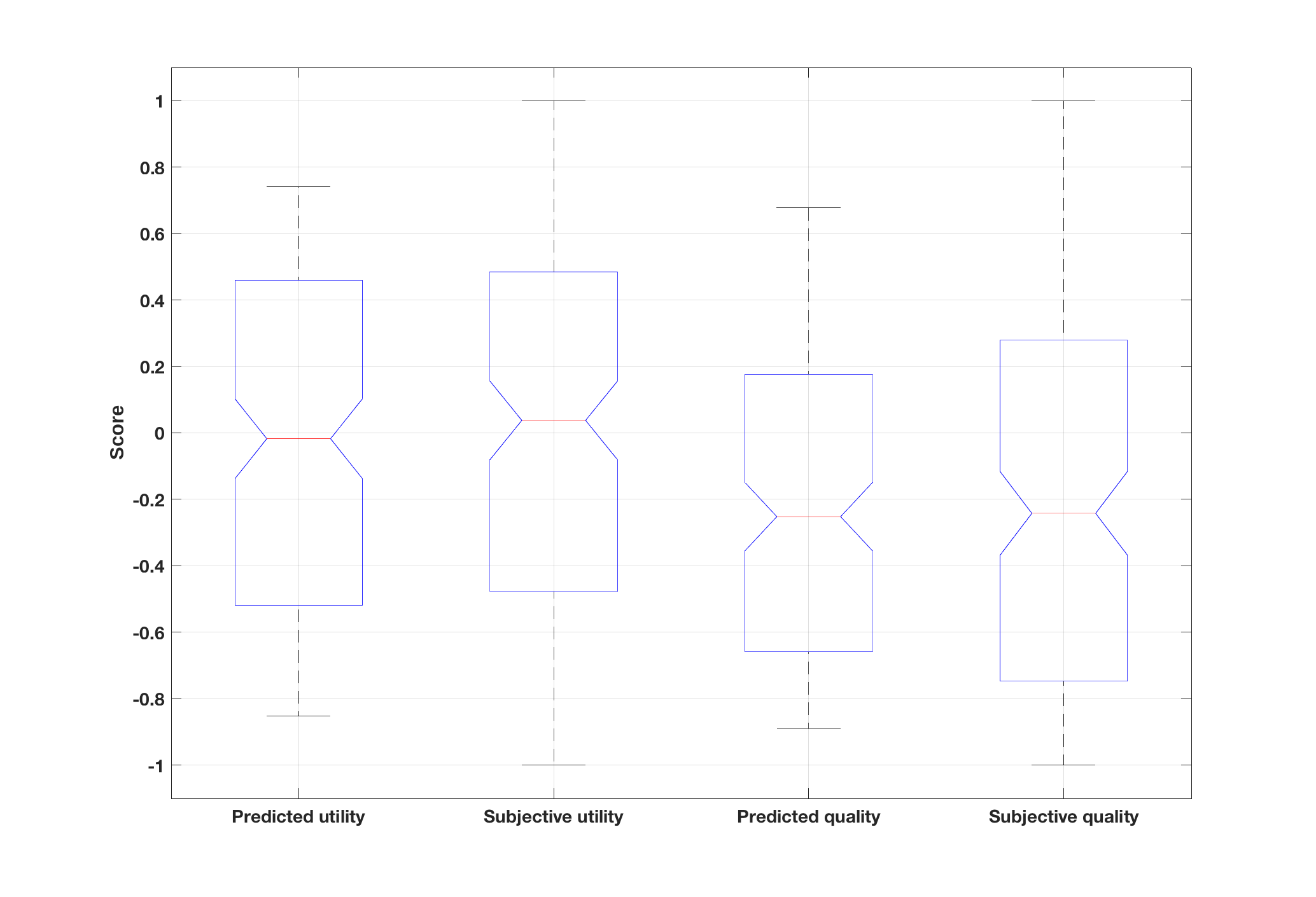}
    \end{center}
\caption{Boxplot of the predicted and subjective scores used in the Kruskal-Wallis test.}
\label{fig-Pred_SubALL}
\end{figure}

To analyze the difference between the two scores (i.e. quality and utility), a non-parametric one-way analysis of variance (Kruskal-Wallis test) \cite{KruskalWallisTest} was performed. This test was applied instead of the classical one-way ANOVA test, since the data do not follow a normal distribution as verified by the Shapiro-Wilk test \cite{ShapiroWilkTest}. Fig. \ref{fig-Pred_SubALL} shows the boxplot obtained for the predicted scores and the subjective ones. As can be seen, the distribution of the predicted utility scores was close to that of the subjective ones, while the distribution of the predicted quality scores was slightly different from that of the subjective ones. \\

The p-value computed between the subjective quality and utility scores (p = 0.002) and that between those predicted (p $<$ 0.001) were less than the significance level 0.05, which means that the difference between the two scores was statistically significant and thus our method clearly differentiated between the quality scores and the utility ones. In addition, the p-value between the predicted and subjective utility scores (p = 0.83) and that between quality scores (p = 0.92) were higher than 0.05. No significant difference was thus detected between our predicted scores and the subjective ones. Their agreement is measured by the correlations reported in Section \ref{sec:SOTA}. \\

\subsection{Comparison with the state-of-the-art}
\label{sec:SOTA}

Table \ref{QualityUtilityComparison} shows the correlation coefficients obtained for utility and quality estimation. The results were compared with state-of-the-art quality and utility estimators: PSNR, SSIM \cite{SSIM}, VIF \cite{VIF}, FSIM \cite{FSIM}, GMSD \cite{GMSD}, NICE \cite{NICE}, MS-DGU \cite{MS-DGU}, BRISQUE \cite{BRISQUE}, NIQE \cite{NIQE}, DIVINE \cite{DIVINE}, VGG-CNN \cite{VGG_CNN} and BF-M \cite{LingJPI18}. The results were also compared with our previous method, called U/Q-CNN, where only one CNN model was used to predict both scores \cite{U_Q_ICIP19}. The first part of this table is dedicated to traditional quality FR and NR estimators, while the second and third parts are dedicated to utility estimators and quality-utility estimators, respectively. Note that BRISQUE, NIQE and DIVINE were retrained on the CU-Nantes dataset. NR methods are shown in italics. The best result of each part is highlighted in bold and the best result regardless of the part is shaded in grey. \\

Among the methods compared in PART 1, FSIM obtained the highest PCC for quality, while VIF obtained the best performances for utility. All the FR estimators achieved high correlations, except PSNR that totally failed to estimate the quality and the utility. Among the NR estimators, DIVINE is the least efficient one. \\

In PART 2, MS-DGU performed the best, closely followed by BF-M. VGG-CNN, which is an NR method, also gives high correlations, outperforming those obtained by NICE. All the utility estimators provided high correlations that were globally superior to those in PART 1.\\

As shown in PART 3, our method accurately predicted the quality and the utility. It performed better than U/Q-CNN with a higher performance gain for utility. In addition, our method outperformed all the compared quality estimators (PART 1) as well as the utility estimators (PART 2). \\

\begin{table}[h!]

\caption{\label{QualityUtilityComparison}Correlations obtained on the CU-Nantes dataset. Methods in PART 1 are initially dedicated to quality assessment. Methods in PART 2 are utility estimators, while methods in PART 3 predict both quality and utility simultaneously. The best result of each part is highlighted in bold and the best result regardless of the part is shaded in grey.}
\centering
\begin{tabular}{|l|c|c|c|c|}
\hline
\hline
\textbf{Method} & \multicolumn{2}{c|}{\textbf{Quality}} & \multicolumn{2}{c|}{\textbf{Utility}}   \\
\cline{2-5}& \textbf{PCC} & \textbf{SROCC} & \textbf{PCC} & \textbf{SROCC} \\ \hline

\rowcolor{Gray}\multicolumn{5}{|c|}{\textbf{PART 1}} \\ \hline
\textbf{PSNR}	&   0.414	&   0.520	    &   0.414  & 0.520	\\ \hline
\textbf{SSIM}	&   0.895	&   0.881	    &   0.833  & 0.851 	\\ \hline
\textbf{VIF}	&   0.927	&   \textbf{0.934}	    &   \textbf{0.943}  & \textbf{0.959} 	\\ \hline
\textbf{FSIM}	&   \textbf{0.932}	&   0.932	    &   0.907  & 0.928 	\\ \hline
\textbf{GMSD}	&   0.915	&   \textbf{0.934}	    &   0.915  & 0.940 	\\ \hline
\textbf{\textit{NIQE}    }	&   0.884	&   0.933	    &   0.892  & 0.928 	\\ \hline
\textbf{\textit{BRISQUE}    }	&   0.858	&   0.863	    &   0.934  & 0.931 	\\ \hline
\textbf{\textit{DIVINE}    }	&   0.470	&   0.765	    &   0.349  & 0.471 	\\ \hline \hline

\rowcolor{Gray}\multicolumn{5}{|c|}{\textbf{PART 2}} \\ \hline
\textbf{BF-M}	&   ---	&   ---	    &   0.961  & 0.961 	\\ \hline
\textbf{NICE}	&   ---	&   ---	    &   0.935  & 0.937 	\\ \hline
\textbf{MS-NICE}	&   ---	&   ---	    &   0.911  & 0.959 	\\ \hline
\textbf{MS-DGU}	&   ---	&   ---	    &   \textbf{0.967}  & \textbf{0.966} 	\\ \hline
\textbf{\textit{VGG-CNN}    }	&   ---	&   ---	    &   0.946  & 0.942 	\\ \hline

\rowcolor{Gray}\multicolumn{5}{|c|}{\textbf{PART 3}} \\ \hline
\textbf{\textit{U/Q-CNN}    }	&   0.955	&   0.959	    &   0.951  & 0.936 	\\  \hline
\textbf{\textit{CBP(VGG19-VGG19)}}	& \cellcolor{Gray}\textbf{0.961}	& \cellcolor{Gray}\textbf{0.964}	& \cellcolor{Gray}\textbf{0.975}	& \cellcolor{Gray}\textbf{0.973} \\
\textbf{\textit{with 120 patches and D=30}}	& \cellcolor{Gray}	& \cellcolor{Gray}	& \cellcolor{Gray}	& \cellcolor{Gray} \\ \hline
\hline
\end{tabular}
\end{table}

\begin{figure}[h!]
    \begin{center}
        \includegraphics[width=0.7\textwidth]{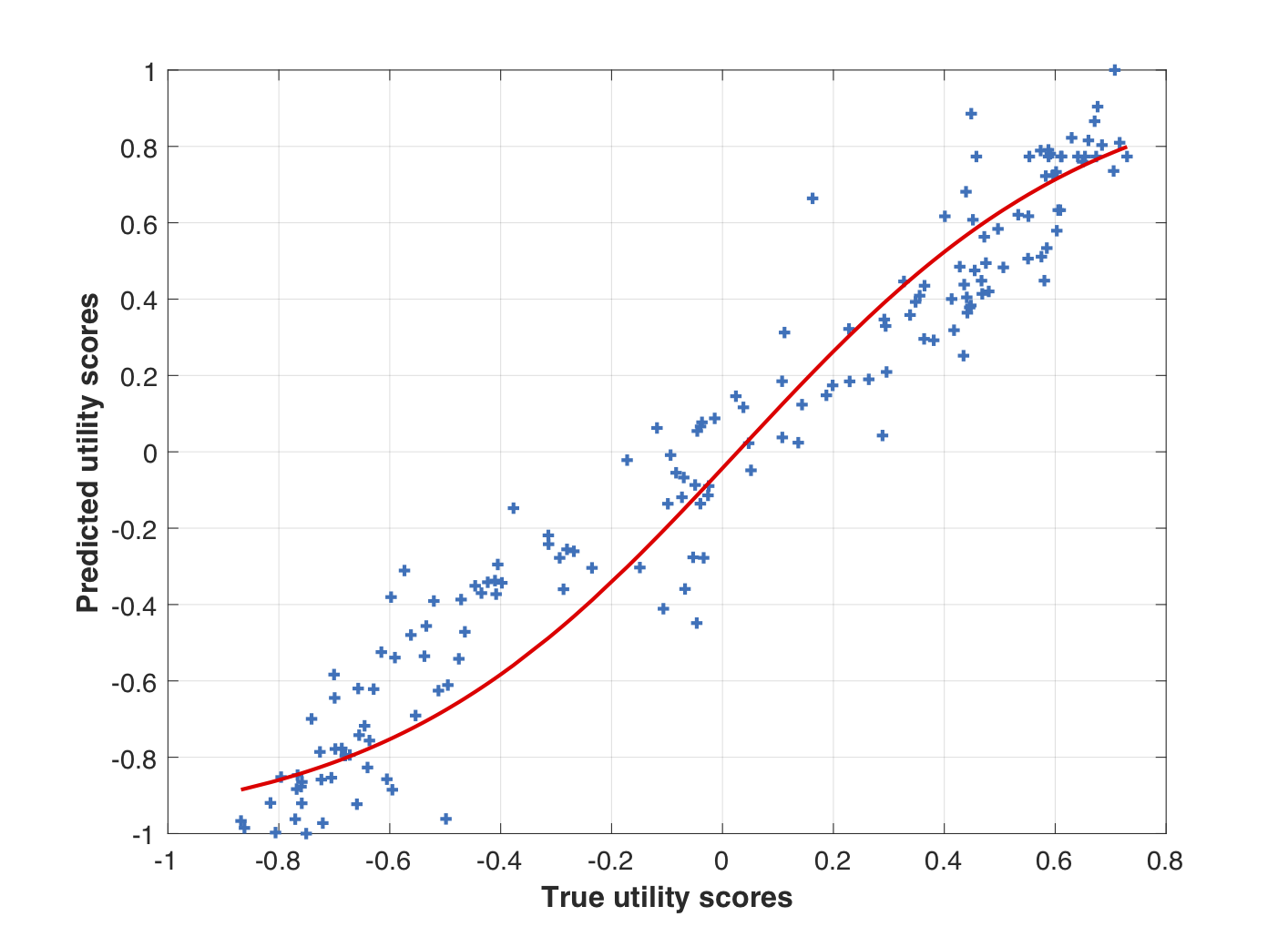}
    \end{center}
\caption{Subjective utility scores vs. predicted utility scores}
\label{fig-UtilityVsPre}
\end{figure}

\begin{figure}[h!]
    \begin{center}
        \includegraphics[width=0.7\textwidth]{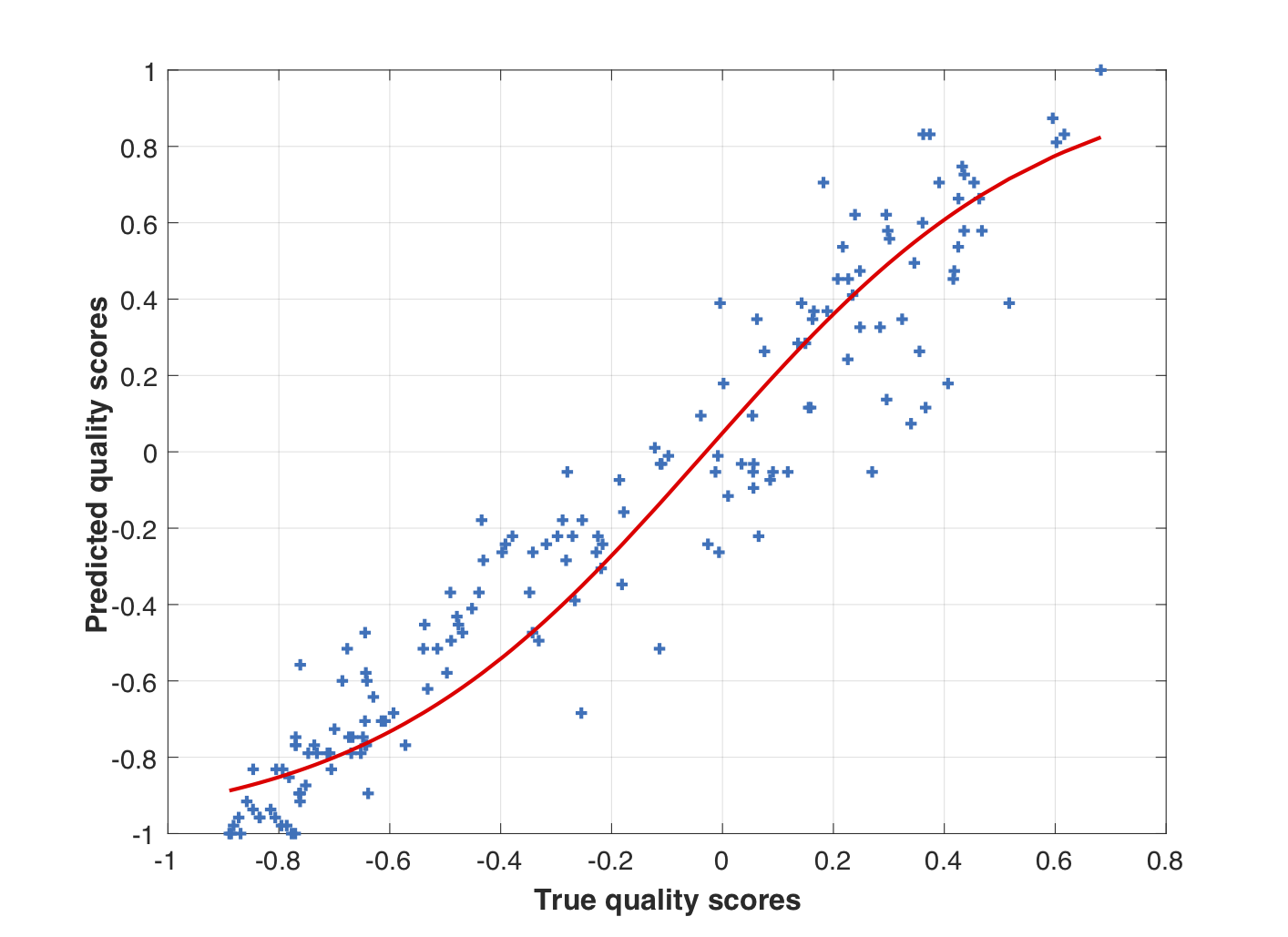}
    \end{center}
\caption{Subjective quality scores vs. predicted quality scores}
\label{fig-QualityVsPre}
\end{figure}

To see the distribution of the predicted scores, Fig. \ref{fig-UtilityVsPre} and \ref{fig-QualityVsPre} show the scatter plots of the predicted utility and quality scores versus their corresponding subjective scores, respectively. The distribution of the predicted scores fit the subjective scores well, since they follow the same direction and are not widely dispersed. Moreover, the distribution of scores in Fig. \ref{fig-UtilityVsPre} (utility) is less dispersed than that in Fig. \ref{fig-QualityVsPre} (quality). \\

\section{Conclusion}
\label{sec:conclusion}

In this paper, we proposed a method for simultaneously estimating the utility and the quality of a given image. A set of patches was first selected based on the saliency information. Two pre-trained CNN models were then modified and fine-tuned to extract specific features for quality and utility assessment. The two extracted feature vectors were combined using the Compact Bilinear Pooling strategy and fed to FC layers to predict the quality and the utility. We performed an ablation study that showed the importance of applying the proposed saliency-based patch selection as well as the influence of the number of fixation points and the relevance of using CBP instead of common pooling strategies. We also compared the filters of the two CNN models as well as the relationship between the subjective and predicted scores. The proposed framework was finally evaluated using the CU-Nantes dataset and the results were compared with state-of-the-art quality and utility estimators by re-training some of them. Our method outperformed all the considered utility and quality estimators with high correlations for both quality and utility. \\

\bibliography{mybibfile}

\end{document}